\documentclass[sigconf,nonacm]{acmart}
\setcopyright{none}
\usepackage{array}
\usepackage{pifont}
\usepackage[per-mode=symbol]{siunitx}

\newcommand{\secref}[1]{Sec.~\ref{#1}}
\newcommand{\figref}[1]{Fig.~\ref{#1}}
\newcommand{\tabref}[1]{Table~\ref{#1}}

\newcommand{\cmark}{\ding{51}}
\newcommand{\xmark}{\ding{55}}

\expandafter\def\expandafter\normalsize\expandafter{\normalsize
     \setlength\abovedisplayskip{0pt}
     \setlength\belowdisplayskip{0pt}
     \setlength\abovedisplayshortskip{0pt}
     \setlength\belowdisplayshortskip{0pt}
}

\makeatletter
\@ifundefined{KV@Gin@artifact}{\define@key{Gin}{artifact}[]{}}{}
\makeatother

\title{Alpaca: An Interactive Platform for Social Robot Navigation}

\author{Pranav Goyal}
\orcid{0009-0004-0996-644X}
\authornote{Equal contribution.}
\affiliation{
  \institution{University of Michigan}
  \city{Ann Arbor}
  \state{Michigan}
  \country{USA}}
\email{prgoyal@umich.edu}

\author{Jiamu Liu}
\orcid{0009-0003-7425-3721}
\authornotemark[2]
\affiliation{
  \institution{University of Michigan}
  \city{Ann Arbor}
  \state{Michigan}
  \country{USA}}
\email{dliujm@umich.edu}

\author{Andrew Stratton}
\orcid{0009-0003-8126-6299}
\authornotemark[2]
\affiliation{
  \institution{University of Michigan}
  \city{Ann Arbor}
  \state{Michigan}
  \country{USA}}
\email{arstr@umich.edu}

\author{Tisha Jain}
\orcid{0009-0007-6346-5955}
\affiliation{
  \institution{University of Michigan}
  \city{Ann Arbor}
  \state{Michigan}
  \country{USA}}
\email{tishaj@umich.edu}

\author{Christoforos Mavrogiannis}
\orcid{0000-0003-4476-1920}
\affiliation{
  \institution{University of Michigan}
  \city{Ann Arbor}
  \state{Michigan}
  \country{USA}}
\email{cmavro@umich.edu}

\renewcommand{\shortauthors}{Goyal et al.}

\begin{document}

\begin{abstract}
Benchmarking in social robot navigation is hindered by the lack of suitable platforms: existing solutions either lack functional capabilities or social presence. Building one with both means integrating mobility, pedestrian perception, control, and interaction, an effort that can dominate the research it supports. We present Alpaca, an open, full-stack mobile platform built from off-the-shelf components to support benchmarking in the field. A dual-Ackermann base reaching \SI{2.0}{m/s} in a compact \SI{0.36}{m^2} footprint allows for maneuvering in crowds, and an aluminum torso of humanlike height \SI{1.5}{m} ensures visibility. A screen, microphone, and speaker enable social interaction, while a 3D LiDAR and camera support perception and navigation. A modular ROS~2 stack integrates tracking, human motion prediction, and control with language-grounded interaction, so navigation can be studied as part of the interaction tasks it serves. We demonstrate the potential of Alpaca to support in-the-field benchmarking through two experiments with research team members: one centered on evaluating state-of-the-art human motion prediction models in a \SI{400}{m^2} atrium; one involving interactive guidance across three different constrained spaces. These experiments illustrate the functional support that Alpaca can provide researchers targeting in-deployment testing of navigational and interactive features. We release the hardware design, bill of materials, and software stack on our project page (\url{https://alpacarobot2026.github.io}) so that the community can reproduce and build upon Alpaca.

\end{abstract}

\keywords{social robot navigation, mobile robot platforms, human motion prediction, robot guides, open-source hardware}

\begin{teaserfigure}
    \centering
    \includegraphics[alt={Three photographs show Alpaca guiding a person through an indoor hallway. In the first, a person asks for a conference room and the robot replies, "Sure! Follow me!" In the second, the robot passes another pedestrian while answering a question about food; an inset shows its mapped route and sensor data. In the third, the robot and person reach the conference room.},width=\textwidth]{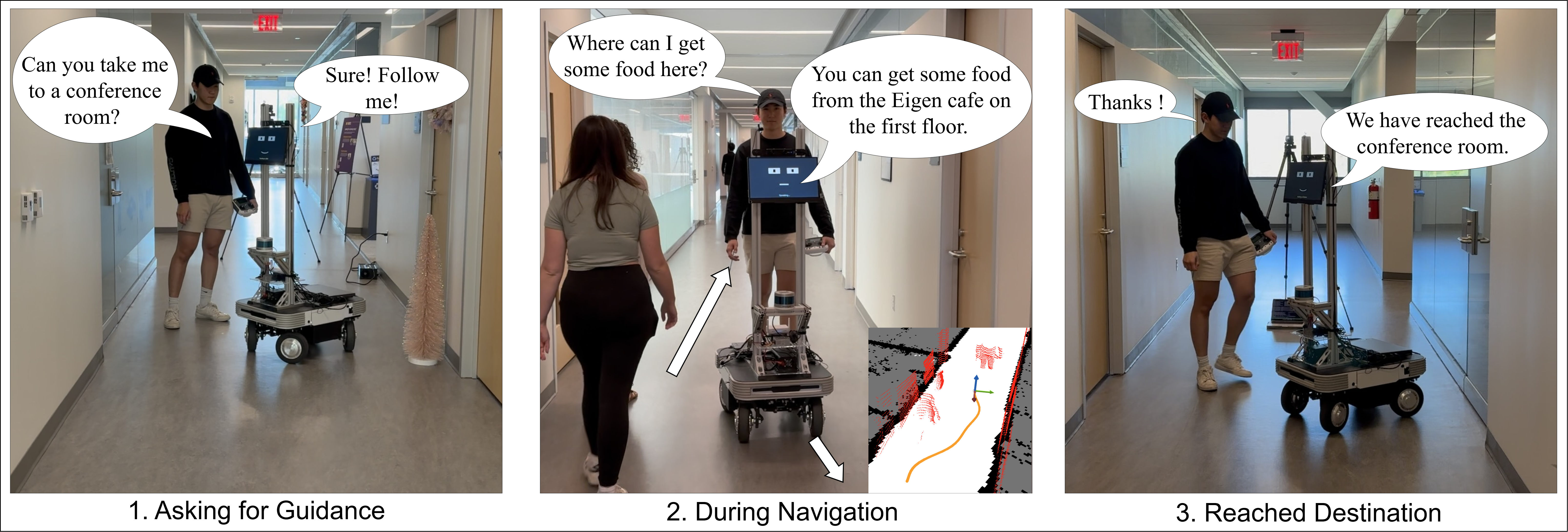}
    \caption{We introduce Alpaca, an open robot platform integrating human motion prediction, navigation, conversational interaction, and social presence to support researchers studying HRI in navigation domains. The storyboard shows Alpaca completing a guidance task while conversing with the guided person in a narrow hallway alongside oncoming pedestrians.}
    \Description{Three photographs show Alpaca guiding a person through an indoor hallway. In the first, a person asks for a conference room and the robot replies, ``Sure! Follow me!'' In the second, the robot passes another pedestrian while answering a question about food; an inset shows its mapped route and sensor data. In the third, the robot and person reach the conference room.}
    \label{fig:third_floor_storyboard}
\end{teaserfigure}

\maketitle

\section{Introduction}
\begin{table*}[t]
\centering
\small
\setlength{\tabcolsep}{2.5pt}
\renewcommand{\arraystretch}{1.0}

\caption{Comparison of representative mobile robot platforms for social navigation research. References are studies that used each platform, whose configurations may differ from those listed. Values are approximate. Costs are indicative US prices at the time of writing, some inflated by import tariffs. $^\dagger$Platform-family variant or unspecified configuration.}
\label{tab:srn_hybrid}

\begin{tabular}{
    @{}
    >{\raggedright\arraybackslash}p{2.4cm}
    *{9}{>{\centering\arraybackslash}p{\dimexpr(\textwidth-2.4cm-18\tabcolsep)/9\relax}}
    @{}
}
\toprule
\textbf{Attribute}
& \textbf{TurtleBot3}
& \textbf{Jackal}
& \textbf{Fetch}
& \textbf{Stretch 2}
& \textbf{TIAGo}
& \textbf{Spot}
& \textbf{Pepper}
& \textbf{Unitree G1}
& \textbf{Alpaca} \\
\midrule

Example Studies
& \cite{kim2024tgrf,arpl2026}
& \cite{karnan2022scand,raj2024rethinkingsocialrobotnavigation}
& \cite{he_robot_2024,taylor2024goalexpressive}
& \cite{Goyal2026LegibilityHRICompanion,Goyal2026LegibilityTHRI,stratton2026pred2nav}$^\dagger$
& \cite{gines2019proxemic,singamaneni2025contextual,preference2024peopleaware}$^\dagger$
& \cite{karnan2022scand,raj2024rethinkingsocialrobotnavigation,xuDynamicProxemics}
& \cite{neggers2022personal,neggers2022speed,zhang2022crowd}
& \cite{wang2026egonav,zhang2026focusnav}$^\dagger$
& This work \\
\midrule

\multicolumn{10}{l}{\textbf{Mobility \& Embodiment}} \\
\midrule

Max Speed (m/s)
& 0.22--0.26
& 2.0
& 1.0
& 0.3
& 1.0--1.5
& 1.6
& 0.56
& $>2.0$
& 2.0 \\

Footprint ($L\times W$, m)
& $0.14\times0.18$
& $0.51\times0.43$
& $0.55\times0.50$
& $0.33\times0.34$
& $0.54\times0.54$
& $1.10\times0.50$
& $0.42\times0.48$
& $0.20\times0.45$
& $0.72\times0.50$ \\

Height (m)
& 0.19 & 0.25 & 1.50 & 1.41 & 1.45
& 0.84 & 1.21 & 1.32 & 1.55 \\

Mobility Class
& Differential
& Skid steer
& Differential
& Differential
& Differential / Omni
& Legged
& Omni
& Bipedal
& Dual Ackermann \\
\midrule

\multicolumn{10}{l}{\textbf{Perception}} \\
\midrule

Representative SRN Sensors
& RGB + 2D LiDAR
& 2D LiDAR
& RGB-D + 2D LiDAR
& RGB-D + 2D LiDAR
& RGB-D + 2D LiDAR
& Stereo cameras
& RGB-D + laser/sonar
& 3D LiDAR + RGB-D
& 3D LiDAR + RGB-D \\

3D Sensing Coverage
& None & None & Frontal & Frontal & Frontal
& Full & Frontal & Full & Full \\

Flexible Sensor Reconfiguration
& \cmark & \cmark & \xmark & \cmark & \cmark
& \cmark & \xmark & \cmark & \cmark \\
\midrule

\multicolumn{10}{l}{\textbf{Interaction}} \\
\midrule

Display / Face
& \xmark & \xmark & \xmark & \xmark & \cmark
& \xmark & \cmark & \xmark & \cmark \\

Speech I/O
& \xmark & \xmark & \cmark & \xmark & \cmark
& \xmark & \cmark & \cmark & \cmark \\
\midrule

\multicolumn{10}{l}{\textbf{Accessibility}} \\
\midrule

Approx. Cost (USD)
& 0.5--1.7k
& 25k
& 50--60k
& 20k
& 50--80k
& 75k+
& 25--32k
& 43--73k
& 18k \\

Open / Reproducible
& \cmark & \cmark & \xmark & \cmark & \xmark
& \xmark & \xmark & \cmark & \cmark \\

\bottomrule
\end{tabular}
\end{table*}

Hardware limitations are a major bottleneck for social robot navigation (SRN)~\cite{mavrogiannis2023challenges}. The design of existing commercial~\cite{Yamamoto2019, Wise2016FetchF, kemp2022designstretchcompactlightweight} and prototype platforms~\cite{wu2023tidybot, ballbot} typically represents a tradeoff between navigational (e.g., humanlike speed levels, extensive sensor suite and compute) and social features (e.g., visible height, communication interfaces, expressive motion). However, SRN requires that both classes of features come together into a unified framework to support smooth deployment in real-world environments~\cite{mavrogiannis2023challenges}. As a result, many SRN studies rely on either ad-hoc modifications of existing platforms~\cite{Trautman2015RobotNI, mavrogiannis2022socialmomentum} or accept limited speed, social presence, sensing, or interaction capabilities without modification~\cite{liu2023intention, gail_depth, Xie_2023}. The chosen robot embodiment and operating limits influence the interactions through which SRN algorithms are evaluated. For instance, \citet{stratton2025complexity} report that small, slowly moving robots can elicit pedestrian avoidance even without performing socially aware maneuvers themselves. Thus, experiments with such platforms may provide limited evidence that an algorithm enables the robot to negotiate shared space. Additionally, studying SRN in the field~\citep{pelikan2024public} requires extensive integration groundwork involving mobility, human modeling, control, and interaction modules before researchers can focus on research. This groundwork is a critical barrier, particularly for groups interested in studying HRI rather than navigation~\cite{nanavati2022wandering}. This barrier has contributed to most SRN experiments taking place in labs~\citep{mavrogiannis2022socialmomentum, stratton2026pred2nav} or simulation~\citep{stratton2025complexity}, while fully autonomous field deployments, which offer the most naturalistic human-robot navigation interactions, remain relatively rare~\cite{mavrogiannis2023challenges}.

Motivated by these gaps, we introduce Alpaca, a mobile robot platform of open design and software built for SRN research. It combines navigational capability, including walking-pace motion and full-surround 3D perception, with social presence, and integrates both through a modular, open software stack. Alpaca is intended for HRI research that demands robust navigation in the field, work that has often had to substitute for autonomy by driving the robot along pre-programmed paths that ignore the participant~\cite{neggers2022personal,neggers2022speed}, teleoperating it without a planner~\cite{zhang2022crowd}, or offloading perception to motion capture and environment-mounted scanners~\cite{mavrogiannis2019effects,satake_approach}. To this end, we contribute: 1) an open hardware design that achieves both navigational capability and social presence from off-the-shelf components; 2) an open, modular ROS~2 stack that couples tracking, human motion prediction, and control with language-grounded interaction; 3) two experiments with research team members, showing how Alpaca supports benchmarking human motion prediction models in the field and serves as an end-to-end platform for navigation-centric interactive tasks such as guidance; 4) a public release of the software, bill of materials, CAD files, and hardware assembly guide, enabling others to reproduce and build upon Alpaca.

\section{Related Work}

\textbf{Algorithms for SRN}.
SRN requires robots to anticipate pedestrian motion and coordinate their actions with people sharing the environment~\citep{mavrogiannis2023challenges}. Approaches differ in how they represent human behavior and account for the influence of robot motion on nearby people. Interaction-aware planning methods model coupled human--robot motion through probabilistic, game-theoretic, or optimization-based formulations~\citep{Trautman2015RobotNI,sun_brne,sicnav}. Learning-based approaches provide complementary mechanisms: reinforcement learning develops navigation policies through simulated encounters~\citep{chen2017cadrl,chen2019crowd}, while inverse reinforcement learning infers navigation preferences from demonstrations~\citep{kretzschmar_ijrr16}. Trajectory forecasting methods represent possible future pedestrian motion that can inform robot planning~\citep{alahi2016sociallstm,gupta2018socialgan,salzmann2023hst}. Beyond anticipating others, legible navigation methods express the robot's passing intentions to support coordination during encounters~\citep{mavrogiannis2022socialmomentum,Goyal2026LegibilityTHRI}. The effectiveness of these methods depends on how their outputs translate into robot behavior during interaction. For example, improved trajectory prediction does not necessarily produce better navigation outcomes or more favorable human impressions~\citep{poddar2023crowd,stratton2026pred2nav}. Robot motion capabilities and sensing conditions further shape the encounters through which methods are evaluated~\citep{stratton2025complexity,mavrogiannis2023challenges}. Studying these dependencies requires a common deployment platform on which prediction, control, and interaction can be varied. Alpaca is such a platform, modularly integrating pedestrian perception, navigation, and communication.

\textbf{Robot Platforms for SRN}. SRN platforms must do more than avoid collisions: they need to track people, move at socially appropriate speeds, and communicate verbally and nonverbally~\citep{BURGARD19993,770401,kanda2010,azenkot2016hri,guerreiro2019cabot}. Robots have been deployed in crowded public spaces for decades: RHINO~\citep{BURGARD19993}, MINERVA~\citep{770401}, and Robotinho~\citep{5326326} guided museum visitors, SPENCER~\citep{triebel2016spencer} escorted passengers through busy airports, and CaBot~\citep{guerreiro2019cabot} provided haptic navigation assistance to blind users. These systems established the value of studying navigation among people, but each was built with a specific deployment in mind rather than reusability, motivating the design of more widely accessible solutions. \tabref{tab:srn_hybrid} compares commonly used platforms over SRN-related attributes. Speed and mobility shape human-paced spatial negotiation~\citep{kruse2013human}, height and interaction interfaces affect social presence and legibility~\citep{rae-takayama-mutlu,kunold_not_2023,he_robot_2024}, sensing coverage determines localization accuracy and the robustness of human tracking~\citep{jia2021lidar3d}, and openness, cost, and reconfigurability determine how readily other labs can reproduce and extend a system. Overall, we observe a tradeoff between navigational capability and social features~\citep{nanavati2022wandering}. Navigation-oriented platforms such as TurtleBot3 and Jackal are accessible and modifiable, but lack social presence (low height, no interactive modalities). Social platforms such as Pepper~\citep{pandey2018pepper} and temi~\citep{robotemi} offer expressive embodiment with displays and speech interfaces, but move below walking speed (0.56 and 1.0\,m/s) and lack full-surround 3D sensing for persistent multi-person tracking. Mobile manipulation platforms such as Fetch~\citep{Wise2016FetchF}, TIAGo~\citep{pages2016tiago}, Stretch~\citep{kemp2022designstretchcompactlightweight}, and the Toyota HSR~\citep{Yamamoto2019} carry richer sensing and human-height torsos, but are likewise slow (0.3--1.5\,m/s) and are designed around manipulation rather than interaction. Spot~\citep{bostondynamicsSpot} reaches near-walking speed (1.6\,m/s) and carries full-surround stereo sensing, but its low-height quadruped form lacks interaction modalities. Quori~\citep{specian2021quoricommunityinformeddesignsocially}, designed specifically for social HRI, has so far been distributed only to a small number of selected groups. Humanoids like Unitree G1 EDU~\citep{unitree_g1_edu} offer capable sensing and manipulation, but introduce the additional challenge of maintaining stability and ensuring safety during pedestrian encounters. Shadow~\citep{torrejon2024shadow} is an open, extensible robot whose design and evaluation center on human following, and MITRO~\citep{alers2012mitro} combines assisted and autonomous navigation with telepresence. Alpaca instead supports navigation development and comparison within interactive tasks, and connects its own dialogue to autonomous task execution. Alpaca uniquely combines navigational and social features by pairing a 2.0\,m/s base and full-surround 3D sensing with a human-height torso, face display, and speech interfaces, built from off-the-shelf components that researchers can reproduce.

\textbf{Empirical Studies in SRN}.
Empirical studies inform the design of SRN by examining how robot behavior affects human movement, comfort, and coordination~\citep{gao-eval}. Prior work has investigated responses to passing distance, direction, and speed~\citep{neggers2022personal,neggers2022speed}, as well as communication through gaze, explicit signals~\citep{he_robot_2024,che2020efficient}, and motion~\citep{mavrogiannis2022socialmomentum}. Interpreting these findings requires attention to embodiment and experimental context~\citep{stratton2026bi3dataset,marpally2026acme}. Crowd gate-crossing experiments with Pepper and an occupied wheelchair revealed different pedestrian responses across platforms, while their unequal speed capabilities restricted the conditions available for comparison~\citep{zhang2022crowd}. A broader review similarly identifies robot size, speed, and sensing as factors shaping navigation encounters~\citep{stratton2025complexity}. Platform capabilities also influence where studies can take place: limited sensing and computation on Kuri motivated a localization-free wandering system to enable deployment in large indoor spaces~\citep{nanavati2022wandering}. Alongside these platform constraints, controlled protocols leave further questions about reactive robot behavior unresolved. For example, studies using fixed robot trajectories to isolate passing-distance effects explicitly identify reactive navigation and field validation as directions for further investigation~\citep{neggers2022speed}. Alpaca addresses this need with an integrated system that supports a joint investigation of navigation and communication in the field.

\section{The Alpaca Platform for Social Navigation}

\begin{figure*}
    \centering
    \includegraphics[alt={Block diagram with a navigation module on the left and an interaction module on the right. In the navigation module, LiDAR feeds localization and human detection and tracking. Localization feeds the global planner, whose plan is segmented into subgoals for the MPPI controller, which also receives human predictions. In the interaction module, audio input passes through real-time transcription to the input prompt, which also receives task-specific information and the task manager's state. The prompt goes to the language model, whose JSON output goes to text-to-speech and back to the task manager. The task manager exchanges goals with the global planner and sends state to the face display, which also receives the controller's rollout.},width=\textwidth]{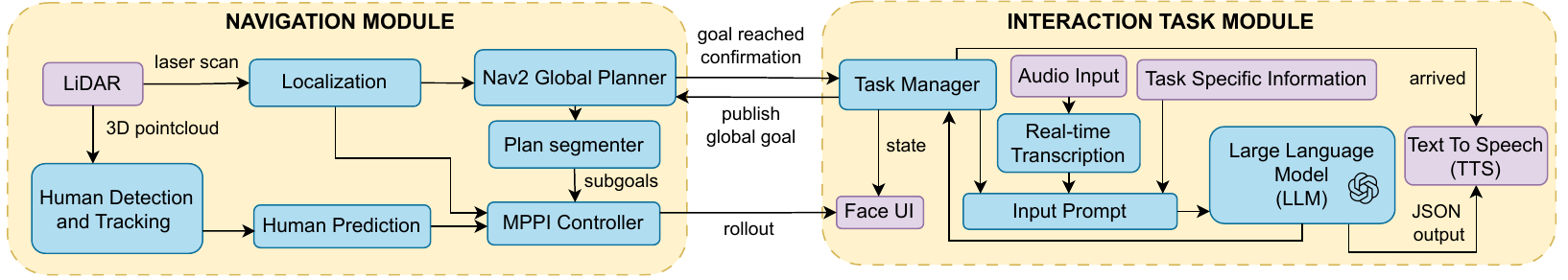}
    \caption{Overview of Alpaca's software architecture. The navigation module localizes the robot and tracks and predicts pedestrians for MPPI control. The interaction task module prompts an LLM with transcribed speech, task information, and task state. The task manager coordinates navigation and the face display. Purple boxes mark inputs and human-facing outputs.}
    \Description{Block diagram with a navigation module on the left and an interaction module on the right. In the navigation module, LiDAR feeds localization and human detection and tracking. Localization feeds the global planner, whose plan is segmented into subgoals for the MPPI controller, which also receives human predictions. In the interaction module, audio input passes through real-time transcription to the input prompt, which also receives task-specific information and the task manager's state. The prompt goes to the language model, whose JSON output goes to text-to-speech and back to the task manager. The task manager exchanges goals with the global planner and sends state to the face display, which also receives the controller's rollout.}
    \label{fig:software_architecture}
\end{figure*}

Alpaca's design is shaped by three key requirements drawn from realistic deployment scenarios: agile mobility for real-time negotiation with pedestrians, robust onboard perception that supports localization and multi-person tracking in cluttered indoor environments, and human-facing interfaces that allow navigation to be studied as part of broader interactive tasks~\cite{mavrogiannis2023challenges, kruse2013human, Trautman2015RobotNI, stratton2026pred2nav, BURGARD19993, 770401, kanda2010, triebel2016spencer}.

\subsection{Hardware Design}

\begin{figure}[t]
    \centering
    \includegraphics[alt={Front view of the 1.55-meter-tall Alpaca robot with labels identifying its Ranger Mini mobile base, safety cushion, power converters, router, aluminum torso, Velodyne LiDAR, monitor, stereo camera, speaker, and microphone. The base is 0.5 meters wide.},width=\linewidth]{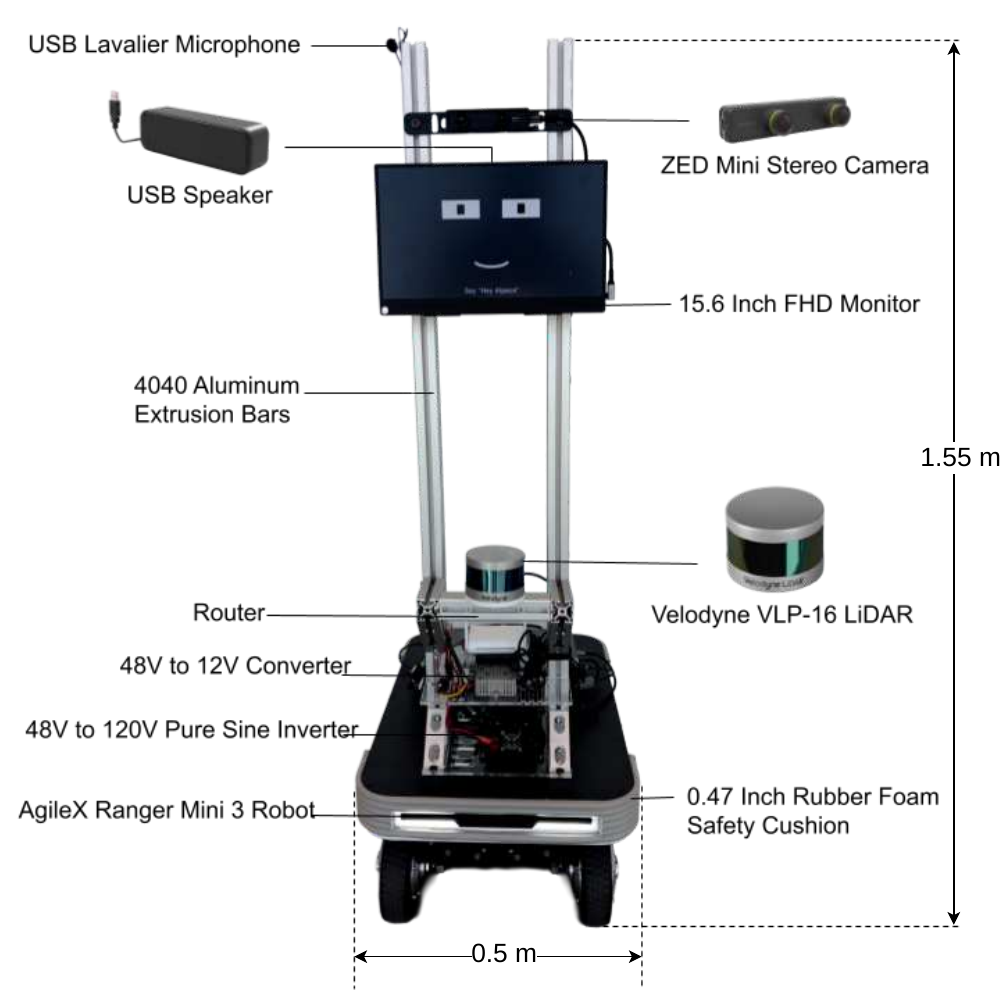}
    \caption{Hardware setup of Alpaca.}
    \Description{Front view of the 1.55-meter-tall Alpaca robot with labels identifying its Ranger Mini mobile base, safety cushion, power converters, router, aluminum torso, Velodyne LiDAR, monitor, stereo camera, speaker, and microphone. The base is 0.5 meters wide.}
    \label{fig:hardware}
\end{figure}

\textbf{Base}. Alpaca is built on an AgileX Ranger Mini 3 base with an elevated torso carrying a 3D LiDAR, a stereo camera, a display, and audio hardware (\figref{fig:hardware}). This base offers a competitive combination of agility (four-wheel dual-Ackermann kinematics), maximum speed (2.0\,m/s), payload to support hardware and carried loads (100\,kg), and cost ($\sim$\$13k in the USA at the time of purchase). The software stack interfaces with the base only through velocity commands and a base-specific kinematics function, so an equally capable base can be substituted should better options become available. The foam cushion around the base provides passive padding intended to soften accidental impacts. Alpaca uses the Ranger Mini's 48~V onboard battery to power the full sensing and compute payload, avoiding a separate battery subsystem. Alpaca provides approximately 2.5~hours of operation while running mobility, compute, LiDAR, camera, display, microphone, and speaker. An onboard router provides an isolated network for connectivity.

\textbf{Torso}. We designed a custom sensor torso from lightweight aluminum extrusion to place sensing and interaction hardware at human-relevant height. This improves line of sight in cluttered spaces, reduces occlusions from furniture and nearby pedestrians, and supports clearer social signaling during HRI~\cite{wang_influence_2019,kunold_not_2023}. The torso is mechanically stable during motion and arranged for unobstructed sensor placement. Because it is built from open extrusion, additional hardware such as near-field sensors, a microphone array, or a delivery container can be mounted without redesign, drawing on the base's 100\,kg payload and the existing 48\,V power bus. 

\textbf{Sensor Suite}. The sensor suite is designed to support both robust navigation and close-proximity human--robot interaction in crowded indoor environments. A Velodyne VLP-16 is the primary sensor for localization, mapping, and full-surround human detection. We prioritize 3D LiDAR because person detection on mobile robots benefits from accurate metric depth, large field of view, and robustness in cluttered scenes, especially in close human proximity~\cite{jia2021lidar3d}. 360-degree sensing is particularly important in SRN, where nearby pedestrians may approach and interact with the robot from beyond a frontal view. LiDAR-based perception has also shown strong performance in crowded settings such as JRDB~\cite{vendrow2023jrdb}. A forward-facing ZED Mini stereo camera complements the LiDAR with frontal cues such as gaze, head orientation, and speaker attention that are useful in close-proximity HRI~\cite{10.5898/JHRI.6.1.Admoni,moon2014,he_robot_2024}. An onboard microphone and speaker support spoken interaction with people. 

\subsection{Software Stack}\label{sec:sw}

Alpaca's software stack is a \mbox{ROS~2} system that tightly couples perception, prediction, and control, supports replacement of individual components to enable embodied comparison of SRN methods, and integrates a language-grounded interaction layer that embeds navigation within broader human-facing tasks (Fig.~\ref{fig:software_architecture}).

\textbf{People and Object Tracking}. The perception stack follows a LiDAR-based tracking-by-detection design. Human detections are produced by RPEA~\cite{GUANG2024123497}, a learned 3D detector chosen for strong performance in crowded scenes~\cite{vendrow2023jrdb}, and tracked using a modified SimpleTrack~\cite{pang2021simpletrackunderstandingrethinking3d} to produce persistent world-frame trajectories for downstream prediction and control.

\textbf{Mapping, Localization, and Planning}. Alpaca uses a 2D navigation stack built on a 3D LiDAR map. The map is projected into a 2D occupancy grid for global planning and localization, allowing map construction to benefit from 3D geometry while retaining a lightweight runtime interface for planar indoor navigation. Robot pose is estimated using AMCL~\cite{fox2003}. Global planning is handled by Nav2's SmacPlannerLattice~\cite{macenski2024smac}, and an intermediate goal-sequencing layer converts the global route into short-horizon subgoals for local execution. This layer uses adaptive lookahead, selecting longer segments on straight corridors and shorter ones near turns and intersections, improving stability in constrained spaces.

\textbf{Human-Aware Control}. Local motion is generated by a Model Predictive Path Integral (MPPI) controller~\cite{williams2017mppi}. The robot state at time $t$ is $s_t = [x_t, y_t, \theta_t] \in SE(2)$, where $(x_t, y_t)$ is the planar position in the global frame and $\theta_t$ the heading. Sampled control sequences are rolled out under a dual-Ackermann motion model with a rotate-in-place fallback for tight maneuvers. The cost is a weighted sum of (i) progress toward the current subgoal and terminal goal distance, (ii) control effort, (iii) obstacle avoidance from the local occupancy costmap, and (iv) a social cost over predicted pedestrian positions along the horizon. The social cost is an asymmetric Gaussian at each predicted position~\cite{kirby_thesis}, elongated along the direction of travel so that the robot passes beside people rather than cutting in front of them. Predictions come from a forecasting module that consumes tracked pedestrian trajectories and publishes them.

\begin{figure}[t]
    \centering
    \includegraphics[alt={Face display in the listening state: two rectangular white eyes and an open mouth on a dark screen.},width=0.48\linewidth]{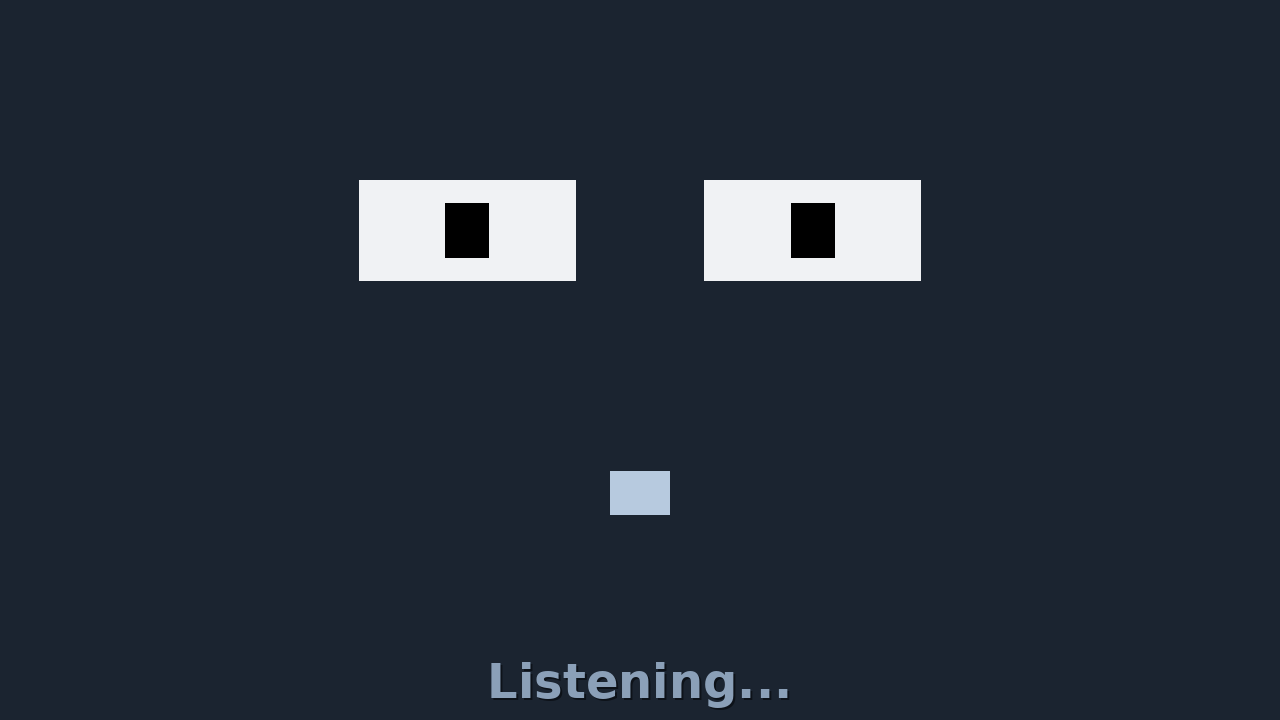}\hfill
    \includegraphics[alt={Face display in the thinking state: two rectangular white eyes and a flat mouth on a dark screen.},width=0.48\linewidth]{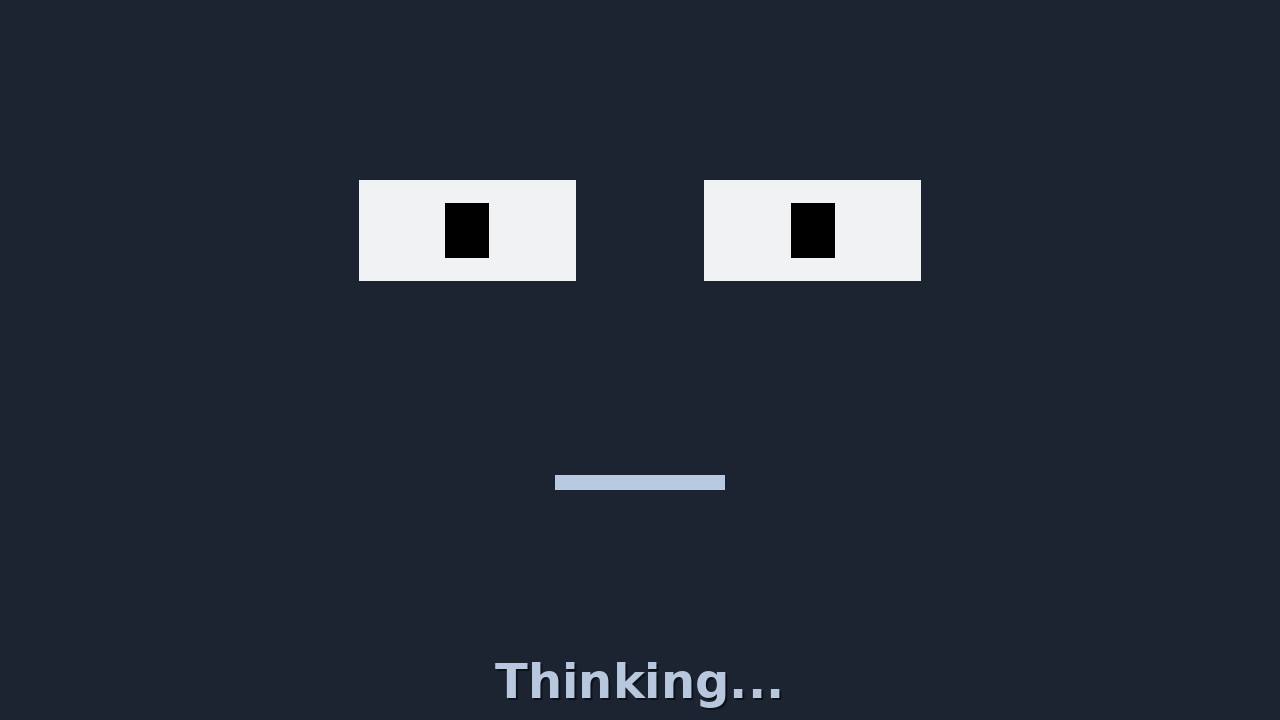}\\[2pt]
    \includegraphics[alt={Face display in the speaking state: two rectangular white eyes and a wavy mouth on a dark screen.},width=0.48\linewidth]{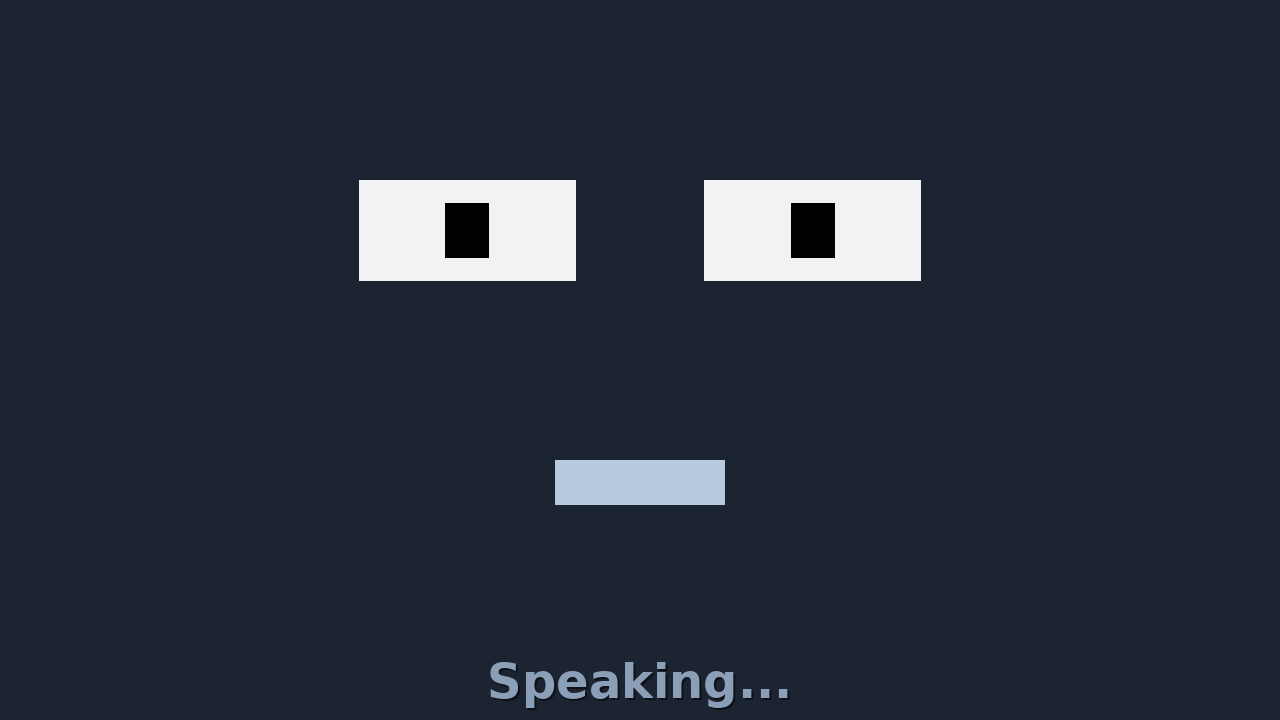}\hfill
    \includegraphics[alt={Face display in the guiding state: two rectangular white eyes and a smile on a dark screen.},width=0.48\linewidth]{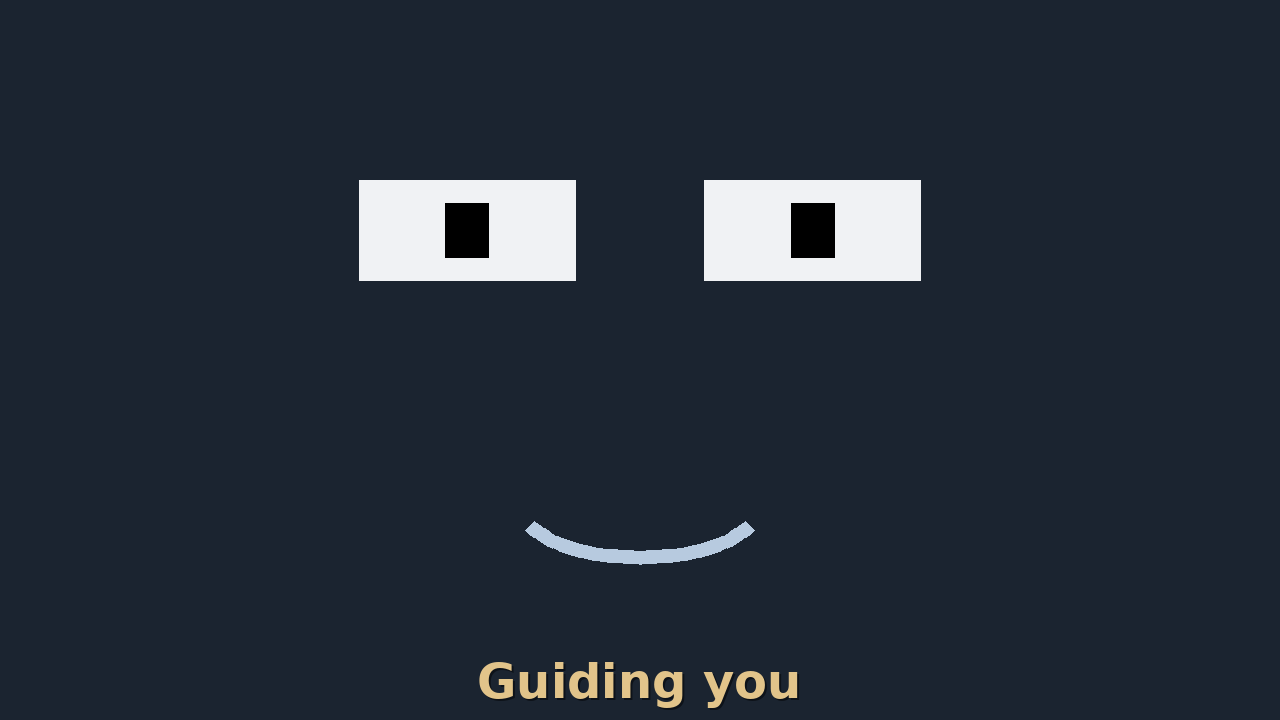}
    \caption{Alpaca's face display states, shown during interaction and navigation. The minimal design conveys task state through eye and mouth changes; during navigation the pupils track the planned direction of motion. The face can be modified as required by the application~\citep{kalegina2018faces}.}
    \Description{Four dark screens, each showing a simple face with two rectangular white eyes and a mouth. Listening has an open mouth, thinking a flat mouth, speaking a wavy mouth, and guiding a smile, with a matching text label beneath each face.}
    \label{fig:faces}
\end{figure}

\textbf{Communication Interface}. \label{sec:interaction}
Because navigation in deployment typically appears as a subtask within a larger human-facing activity, Alpaca includes an interaction layer that translates spoken requests into structured task execution (\figref{fig:software_architecture}, right). Speech from the onboard microphone is transcribed by a cloud speech-to-text service (OpenAI \texttt{gpt-4o-transcribe}) and, after a wake phrase (``Hey Alpaca''), passed to a large language model (OpenAI \texttt{gpt-4o}) together with a system prompt encoding the deployment's named destinations, their descriptive tags and map coordinates, and the current dialogue state. The model returns a fixed schema specifying the verbal response, the inferred destination, the next action, and whether the utterance was addressed to the robot, which suppresses responses to background speech. A task manager consumes this output, maintains the robot state (idle, awake, guiding, arrived), sends confirmed destinations to the navigation module as goals, and voices responses through a text-to-speech service (OpenAI \texttt{tts-1-hd}). Stop phrases are matched directly on the transcript and cancel navigation without a model call. The full prompt and schema are included in the released code. Researchers can adapt Alpaca to other tasks, such as delivery or visitor assistance, by editing the prompt and the named locations. To complement speech, a lightweight face display shows four task-state expressions (\figref{fig:faces}), following evidence that minimally anthropomorphic faces convey state and attention without uncanny impressions~\cite{macdorman2010,Bartneck2009}. While conversing, Alpaca rotates toward the current speaker using TalkNCE-based active-speaker detection~\cite{jung2023talknce}. During navigation, the pupils shift toward the turning direction of the controller's selected rollout, so that gaze anticipates the planned motion~\cite{10.5898/JHRI.6.1.Admoni,moon2014,Dragan-2013-7732,Goyal2026LegibilityHRICompanion}.

\subsection{Reproducing Alpaca}
The configuration used in this paper is a full-featured build. Its approximate cost of \$18k (\tabref{tab:srn_hybrid}) is dominated by the mobile base (\$13k), with the remainder covering the 3D LiDAR, the GPU laptop, the stereo camera, the display, and the audio and power hardware. Because the torso is standard aluminum extrusion and the software addresses each sensor through a ROS~2 topic, individual components can be exchanged to fit a lab's budget or research focus. A lower-cost 3D LiDAR can replace the VLP-16. The stereo camera can be omitted if active-speaker tracking is not needed. Assembly requires only hand tools apart from one machined cross-beam and a few 3D-printed and laser-cut mounts. The Alpaca project page (\url{https://alpacarobot2026.github.io}) provides the bill of materials with purchase links, CAD and fabrication files, assembly instructions, the ROS~2 software with pretrained models, and the URDF and Gazebo simulation. Together, these resources allow researchers to reproduce Alpaca or adapt it to their own social navigation studies.

\section{Experiments} \label{experiments}

We discuss two experiments demonstrating how Alpaca could support varied navigation-centric HRI tasks. First, we show how Alpaca can support algorithm benchmarking through an example task of evaluating human motion prediction models. Second, we demonstrate how Alpaca can serve as a platform to support interactive use cases through an interactive guidance task. Across both experiments, research team members performed scripted behaviors, subjecting Alpaca to repeatable interactions. These experiments are proof-of-concept demonstrations of the capabilities HRI researchers need to run full-scale user studies on social and navigational questions. For operation near people, we limited linear speed to 0.7\,m/s and angular rate to $\pm1.0$\,rad/s. A toggle switch on the handheld remote served as a manual stop. When switched on, it set the velocity commands to zero within one 50\,ms control cycle.

\subsection{Experiment 1: Human Motion Prediction Benchmarking}\label{sec:prediction-eval}

This section illustrates how researchers can use Alpaca to benchmark components of the SRN pipeline on a physical robot in its deployment environment. We study human motion prediction by navigating under four different prediction models. The resulting perception, prediction, and navigation behavior is evaluated against externally recorded ground-truth trajectories.

\begin{figure}[t]
    \centering
    \includegraphics[alt={A top-down map of a 15 by 8 meter atrium shows tables as obstacles, triangular robot and human goals, many pale green human trajectories, and thicker red robot trajectories crossing between goals.},width=\linewidth]{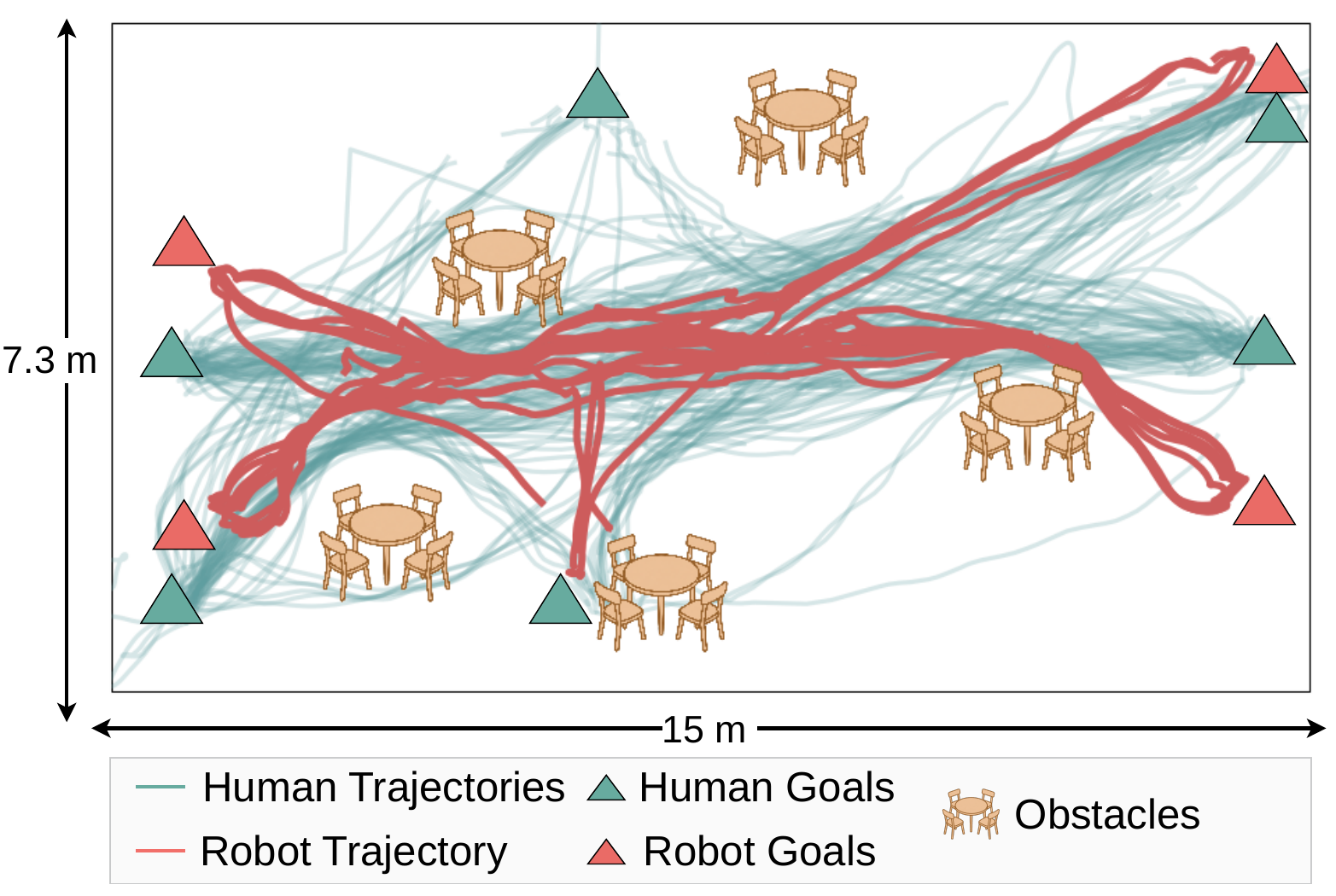}
    \caption{Experiment 1 experimental layout with overlaid robot and human trajectories.}
    \Description{A top-down map of a 15 by 8 meter atrium shows tables as obstacles, triangular robot and human goals, many pale green human trajectories, and thicker red robot trajectories crossing between goals.}
    \label{fig:atrium_traj_layout}
\end{figure}

\textbf{Task}. We adapted an experimental protocol commonly used in SRN studies~\cite{stratton2026pred2nav, stratton2026bi3dataset, poddar2023crowd, mavrogiannis2022socialmomentum, schreiter2024thormagni} to a \SI{400}{m^2} atrium. Unlike these studies, which took place in-lab with the environment structured to replicate real settings, the atrium is a real deployment environment with a natural static obstacle arrangement. Additionally, unlike these studies, which used high-accuracy motion capture for tracking, this setting requires handling pose uncertainty. In each trial, four members of our research group began at the corners of a rectangular space and walked through a scripted sequence of goals, as shown in~\figref{fig:atrium_traj_layout}, while Alpaca simultaneously navigated the workspace, visiting a random sequence of the same goals. \emph{Scripting pedestrian motion ensures repeatability, so differences between controllers can be attributed to the prediction model rather than variations in human behavior}. Alpaca allows the same protocol in the field.

\textbf{Models}. We instantiated four robot controllers, each integrating a different human motion prediction model into the MPPI controller of~\secref{sec:sw}: 1) MoFlow, a flow-matching approach distilled into a student model for real-time inference~\cite{fu2025moflow}; 2) AutoBots, a latent-variable transformer approach~\cite{girgis2022autobots}; 3) EqMotion, a deterministic $E(2)$-equivariant approach~\cite{xu2023eqmotion}; 4) Constant Velocity (CV), a baseline commonly used in human motion prediction and SRN~\cite{cv_teach,rudenko2020survey,stratton2026pred2nav}. All learned models were trained on the ZARA1 split of the ETH/UCY~\cite{pellegrini2009ethdataset,lerner2007ucydataset} benchmark with an 8-step history and 12-step horizon at 0.4\,s, using $SE(2)$ data augmentation and default hyperparameters. \tabref{tab:offline_pred} reports offline performance with best-of-$N$ minADE/minFDE, the standard metrics used to evaluate human motion prediction algorithms~\cite{rudenko2020survey, stratton2026pred2nav, fu2025moflow, xu2023eqmotion, girgis2022autobots}, and with ADE/FDE of the expected trajectory, which is what the controller consumes since ground truth is unavailable at runtime to select the best mode. The learned models outperform CV on minADE/minFDE, yet CV matches the best learned model on the expected trajectory. All predictors ran onboard on the laptop's RTX 4070 GPU. 

\begin{table}[t]
\centering
\setlength{\tabcolsep}{4pt}
\caption{Offline prediction error (m) on ETH/UCY, averaged over five held-out scenes. minADE/minFDE score the best of $N{=}20$ samples, and ADE/FDE score the expected trajectory. Bold marks the lowest error per column.}
\label{tab:offline_pred}
\begin{tabular*}{\columnwidth}{@{}l!{\extracolsep{\fill}}c!{\extracolsep{0pt}}c@{}}
\toprule
Model & \shortstack{Best-of-$N$\\minADE / minFDE $(m)$} & \shortstack{Expected trajectory\\ADE / FDE $(m)$}\\
\midrule
AutoBots         & 0.54 / 0.96 & 0.71 / 1.36\\
EqMotion         & 0.46 / 0.78 & 2.94 / 4.09\\
MoFlow           & \textbf{0.31} / \textbf{0.59} & \textbf{0.57} / 1.20\\
MoFlow (student) & 0.34 / 0.65 & 0.62 / 1.30\\
CV               & 0.57 / 1.17 & \textbf{0.57} / \textbf{1.17}\\
\bottomrule
\end{tabular*}

\end{table}

\begin{figure}[t]
     \centering
    \includegraphics[alt={Four panels show the same overhead atrium scene for Constant Velocity, AutoBots, MoFlow, and EqMotion. Colored dashed arrows show each model's pedestrian forecasts, white curves show pseudo-ground-truth trajectories, and a cyan arrow shows the robot rollout. The forecast direction and length differ visibly among the four models.},width=\columnwidth]{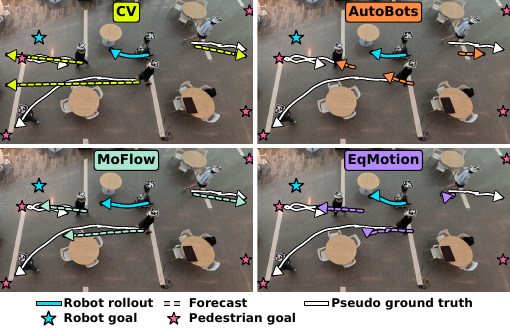}
    \caption{Example of how models make forecasts, resulting in different control behavior from Experiment 1.}
    \Description{Four panels show the same overhead atrium scene for Constant Velocity, AutoBots, MoFlow, and EqMotion. Colored dashed arrows show each model's pedestrian forecasts, white curves show pseudo-ground-truth trajectories, and a cyan arrow shows the robot rollout. The forecast direction and length differ visibly among the four models.}
    \label{fig:atrium_prediction_snapshots}
\end{figure}

\textbf{Process}. We recorded four trials per controller, 16 in total, totaling 54.5 minutes of synchronized robot and pedestrian data. Pseudo-ground-truth human and robot trajectories were collected using AprilTags~\cite{wang2011apriltag} mounted on the robot and on helmets worn by pedestrians, recorded by two overhead RGB cameras (see~\figref{fig:atrium_prediction_snapshots}). Each trial lasted 3.4 minutes on average (191--235\,s), yielding 64 ground-truth pedestrian trajectories (9.2\,km in total; \figref{fig:atrium_traj_layout}) and 29,704 prediction instances across the 16 trials. From these, we extract 31,802 forecast--pedestrian segments for evaluation, each a 4.8\,s forecast for one tracked pedestrian. In duration, this single experiment is comparable to pedestrian benchmarks such as ETH/UCY~\cite{pellegrini2009ethdataset,lerner2007ucydataset} ($\sim$43\,min combined) and JRDB~\cite{martin2021jrdb} ($\sim$64\,min).

\textbf{Perception}. We first quantify localization and tracking performance, since both bound what the downstream prediction and navigation results can show. AMCL mean position error was $0.35$\,m (RMSE $0.37$\,m) relative to the AprilTag-based robot trajectory, below the robot's own 0.5\,m footprint width. For pedestrian tracking, mean precision was $0.87$, recall was $0.32$, and MOTP, the mean localization error of matched tracks, was $0.25$\,m. Across 724 tracks, the median track length, measured from the first to the last report of each track ID, was 5.2\,s (IQR 1.7--10.1\,s). High precision indicates the tracks the controller received were rarely spurious. The 0.25\,m tracking error is well below the deployed prediction errors reported below, so tracking noise is not the dominant source of forecasting error in this experiment. Recall was 0.55 within 5\,m of the robot and 0.17 beyond 5\,m, so low recall mostly reflects pedestrians far from the robot, which the controller weighs least.

\textbf{Prediction}. \tabref{tab:atrium_prediction} reports means and medians over all segments. For inference we take each pedestrian in each trial as the unit of analysis (64 units, 16 per model) and fit a linear mixed model with prediction model as a fixed effect and crossed random intercepts for trial and pedestrian, since the same four pedestrians walked in every trial; pairwise contrasts are Holm-corrected. Deployed errors are up to roughly three times the offline values in~\tabref{tab:offline_pred}, reflecting tracking noise, localization error, and distribution shift from ETH/UCY to the atrium. Deployed accuracy differs across models (ADE and FDE, both $p{<}0.001$). AutoBots is significantly more accurate than every other model on both metrics (all $p{<}0.001$), and CV has lower ADE than EqMotion ($p{=}0.007$). Neither offline metric anticipated this ordering. MoFlow and EqMotion, the best by minADE, were least accurate in deployment, while CV, the weakest by minADE, ranked second.

\begin{table}[t]
\centering
\setlength{\tabcolsep}{2.4pt}
\newcommand{\pmsd}[2]{#1\,{\small$\pm$\,#2}}
\caption{Experiment 1 prediction model performance. Statistics are across segments, each a 4.8\,s forecast (12 steps of 0.4\,s) scored against AprilTag pseudo-ground truth.}
\label{tab:atrium_prediction}
\resizebox{\linewidth}{!}{\begin{tabular}{@{}lrcccc@{}}
\toprule
 & & \multicolumn{2}{c}{ADE (m)} & \multicolumn{2}{c}{FDE (m)}\\
\cmidrule(lr){3-4}\cmidrule(l){5-6}
Model & \# of Segments & Mean & Median & Mean & Median\\
\midrule
AutoBots & 7,865 & \pmsd{1.39}{0.02} & \pmsd{1.23}{0.02} & \pmsd{2.63}{0.07} & \pmsd{2.38}{0.10}\\
CV       & 6,772 & \pmsd{1.68}{0.17} & \pmsd{1.38}{0.20} & \pmsd{3.28}{0.27} & \pmsd{2.69}{0.35}\\
MoFlow   & 8,685 & \pmsd{1.84}{0.08} & \pmsd{1.79}{0.09} & \pmsd{3.26}{0.11} & \pmsd{3.25}{0.15}\\
EqMotion & 8,480 & \pmsd{1.95}{0.08} & \pmsd{1.77}{0.08} & \pmsd{3.40}{0.16} & \pmsd{3.33}{0.22}\\
\bottomrule
\end{tabular}
}
\end{table}

\textbf{Navigation}. \tabref{tab:atrium_nav} reports closed-loop navigation metrics for the same trials. Following prior work~\citep{stratton2026pred2nav,mavrogiannis2019effects}, we analyze human acceleration per pedestrian and trial, path length and navigation time (duration of non-zero velocity commands) per trial, and minimum distance over close-interaction segments, the 265 intervals in which the robot and a pedestrian came within 1\,m. Acceleration and minimum distance use the mixed model from the prediction analysis, so that observations sharing a trial or pedestrian are not treated as independent, while path length and navigation time are compared with a Kruskal--Wallis test. We found no statistically detectable difference in the measured navigation outcomes at this sample size (human acceleration $p{=}0.51$, minimum distance $p{=}0.19$, path length $p{=}0.26$, navigation time $p{=}0.37$). \emph{Overall, the clear separation of the models in deployed forecasting accuracy therefore did not translate into equivalent differences in navigation performance in these trials}. Qualitative differences between the controllers are shown in~\figref{fig:atrium_prediction_snapshots}. This finding extends observations from prior lab studies~\citep{stratton2026pred2nav,poddar2023crowd} to field settings, suggesting that more emphasis should be placed on how a prediction model interfaces with the robot's localization, tracking, and control stack.

\textbf{Takeaways}. Setting up this experiment took two people about six hours, mapping the atrium once with Alpaca's onboard LiDAR pipeline, placing the fiducials, and calibrating the two overhead cameras. The recordings themselves required under an hour of robot operation. The experiment relied on three properties of Alpaca's software design. First, prediction is an isolated module behind a fixed interface. Each predictor consumes the tracker output and publishes forecasts as a common message consumed by the MPPI social cost, so exchanging models meant swapping a single node with tracking, planning, and control unchanged. Second, the navigation stack used one parameter set for all four controllers. Third, ROS~2 recording of all onboard streams, time-aligned with the external pseudo-ground truth, supported evaluation from tracking through forecasting to closed-loop navigation.

\begin{table}[t]
\centering
\small
\setlength{\tabcolsep}{2pt}
\caption{Atrium navigation in Experiment 1 (mean $\pm$ SD). Close-interaction (CI) segments are intervals with the robot within 1\,m of a pedestrian. Minimum distance is per segment, acceleration per pedestrian and trial, and path length and time per trial. No metric differs significantly across models. }
\label{tab:atrium_nav}
\begin{tabular*}{\columnwidth}{@{\extracolsep{\fill}}lrcccc@{}}
\toprule
 & CI & Min. & Human & Path & Nav. \\
Model & seg. & dist. (m) & acc. (m/s$^2$) & length (m) & time (s) \\
\midrule
AutoBots & 59 & $0.71\pm0.27$ & $2.07\pm0.45$ & $84.8\pm4.3$ & $148.7\pm15.9$ \\
CV       & 71 & $0.77\pm0.18$ & $1.98\pm0.43$ & $81.4\pm5.2$ & $132.5\pm4.2$ \\
MoFlow   & 55 & $0.67\pm0.26$ & $2.06\pm0.54$ & $81.0\pm3.1$ & $142.1\pm14.5$ \\
EqMotion & 80 & $0.71\pm0.24$ & $2.09\pm0.48$ & $86.0\pm4.6$ & $136.7\pm2.3$ \\
\bottomrule
\end{tabular*}

\end{table}

\subsection{Experiment 2: Guide Robot Deployment}
We instantiate a conversational guide robot setting to demonstrate how Alpaca supports the study of navigation-centric interactive tasks (see~\figref{fig:third_floor_storyboard}). Research team members used scripted requests to test whether Alpaca could resolve a destination, guide a person, and respond during navigation in three building environments.

\textbf{Guide Robot Implementation}. We use the interaction layer of~\secref{sec:interaction} with a task-specific prompt containing a task description, example exchanges, and a dictionary of each area's landmarks with descriptive tags, so a destination can be named directly or inferred from a stated need (e.g., ``I'm hungry'' resolves to the kitchen). The layer stays active during guidance, so the guided person can ask questions or ask the robot to stop, resume, or change destination, which replaces the current goal. On arrival, the robot announces it and returns to conversation. For human motion prediction we use MoFlow, which has the lowest offline error among the learned predictors on both metrics (\tabref{tab:offline_pred}), through its student model, which runs in real time onboard.

\textbf{Standalone Interaction Evaluation.} Separately from the guidance trials, we evaluated the interaction layer with the robot stationary. A research team member spoke scripted multi-turn dialogues in 26 trials, 14 using the hallway dictionary and 12 using the atrium dictionary. Each script began with a destination request, stated either by name or as an intent to be inferred (e.g., ``I'm thirsty''), and continued with a clarification turn and a turn issued in the guiding state, together covering ambiguity resolution, rerouting, cancellation, and questions. A trial succeeded if the interaction layer reached the intended dialogue state and action, such as issuing a navigation goal to the correct destination or cancelling active guidance. All 26 trials succeeded, although 3 (11.5\%) required one repeated utterance because of incomplete speech capture, and all four cancellation requests were executed. The corpus-level word error rate over logged spoken turns was 6.6\%, indicating the interaction layer handles the task vocabulary reliably. The guidance trials additionally assess it under deployment conditions, with a following person, bystanders, and motor noise.

\begin{figure}[t]
    \centering
    \includegraphics[alt={Four map panels: Hallway 1, Hallway 2, and the atrium in furniture layouts A and B. Blue curves show the robot's paths between labeled start points and destinations such as rooms, a water fountain, a stage, and a back exit; crimson curves show pedestrian tracks crossing and running alongside the robot paths.},width=\columnwidth]{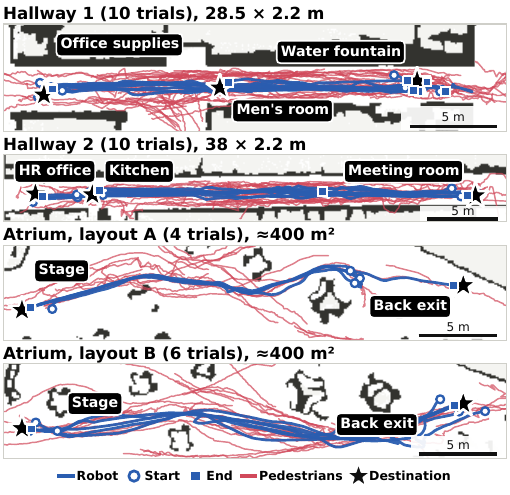}
    \caption{Robot paths (blue) and onboard pedestrian tracks (crimson) from the 30 guidance trials, overlaid on the maps of the three deployment areas. The atrium is shown in both furniture layouts encountered during the trials.}
    \Description{Four map panels: Hallway 1, Hallway 2, and the atrium in furniture layouts A and B. Blue curves show the robot's paths between labeled start points and destinations such as rooms, a water fountain, a stage, and a back exit; crimson curves show pedestrian tracks crossing and running alongside the robot paths.}
    \label{fig:guide_trajectories}
\end{figure}

\textbf{Experimental Setting}. We deployed the guide robot in three locations (\figref{fig:guide_trajectories}): Hallway~1, a 28.5\,m corridor with a mid-route room and T-junction; Hallway~2, a narrow 38\,m corridor of 2.2\,m width; and the $\sim$\SI{400}{m^2} atrium used in~\secref{sec:prediction-eval}. Because building occupants regularly move the atrium's furniture, it appears in two layouts. We conducted 30 trials, 10 per location, with the atrium trials split across its two layouts (4 and 6). All participants were research team members. In each trial, one of three members acted as the guided person, and three to five others walked naturally as pedestrians between designated endpoints throughout the location.

\textbf{Trial Procedure}.
Each trial was assigned an interaction condition in advance. The guided person requested a destination directly (``Take me to the back exit''), through an intent from which it had to be inferred (``I need to print something''), or ambiguously, and some trials added a question during navigation or a stop followed by a resume or destination change. Utterances came from a prepared prompt list, but the guided person chose when to speak. Alpaca confirmed the destination aloud, asking for explicit confirmation when it was inferred or ambiguous, and then navigated there autonomously while the guided person followed. No operator assistance occurred in any trial. Across the 30 trials, the guided person attempted eight in-navigation questions and six mid-guidance interventions, including three destination changes. 

\begin{table}[t]
\centering
\setlength{\tabcolsep}{3pt}
\caption{Experiment 2 navigation (mean $\pm$ SD, 10 trials per location). Minimum distance is the closest robot--bystander approach per trial, and acceleration is averaged per bystander track. Path efficiency excludes destination-change trials.}
\label{tab:demo_navigation}
\begin{tabular*}{\columnwidth}{@{}l!{\extracolsep{\fill}}c!{\extracolsep{0pt}}cc@{}}
\toprule
Metric & Hallway 1 & Hallway 2 & Atrium \\
\midrule
Min.\ distance\ (m)             & $0.88\pm0.25$ & $0.93\pm0.36$ & $1.14\pm0.28$ \\
Human acceleration\ (m/s$^2$) & $3.01\pm0.39$ & $2.95\pm0.57$ & $3.02\pm0.30$ \\
Path length (m)              & $21.5\pm3.9$  & $27.3\pm3.8$  & $27.4\pm4.5$  \\
Path efficiency              & $0.96\pm0.04$ & $0.97\pm0.02$ & $0.93\pm0.03$ \\
Navigation\ time (s)               & $40.5\pm8.6$  & $47.1\pm5.1$  & $45.5\pm7.8$  \\
\bottomrule
\end{tabular*}
\end{table}

\textbf{Measures}.
We evaluate navigation from the first navigation goal to arrival, since the robot stays stationary through the preceding conversation. Robot pose and pedestrian tracks come from onboard AMCL and SimpleTrack, without external ground truth. Close-interaction segments were too sparse for the segment-level statistic, so we report each trial's closest bystander approach. Closest approach and acceleration, averaged per bystander track (57, 44, and 27), exclude the guided person. Path efficiency is displacement over path length and omits each location's destination-change trial.

\textbf{Results}. Alpaca identified the intended destination in every trial and completed guidance in nearly all of them (\tabref{tab:demo_interaction}). During guidance, it answered most questions and executed most requests to stop, resume, or change destination. Responses began, on average, 2.3--3.0\,s after speech recognition completed, below the 4\,s that users tolerated in a service-robot study~\cite{peng2020understanding}. Some utterances required the guided person to repeat because the microphone failed to capture speech or the interaction module was still processing an earlier turn. During an unsuccessful mid-guidance destination change, the interaction module verbally acknowledged the new destination but did not issue the corresponding navigation goal. Table~\ref{tab:demo_navigation} summarizes Alpaca's navigation performance during guidance. Path efficiency was highest in Hallway~2 and lowest in the atrium, consistent with deviation around its obstacles. Closest-approach distances were comparable across locations, and bystander acceleration was similar, suggesting comparable levels of pedestrian speed and direction changes. Navigation time was shortest on the shorter Hallway~1 routes and similar on the longer Hallway~2 and atrium routes.

\textbf{Takeaways}.
Recording interaction and navigation within the same trials lets researchers examine how failures propagate between modules, as illustrated by the resume request acknowledged verbally but not passed to navigation. Forecast smoothing reduced frame-to-frame jitter, but encounters with rapid close-range motion suggested a tradeoff between prediction stability and timely avoidance, with delayed responses accompanying reduced clearance. Pedestrians frequently yielded to Alpaca, showing that successful passage also involved adaptation by the people around it. These qualitative observations illustrate how deployment can help researchers formulate further questions about the interplay between navigation algorithms, robot embodiment, and pedestrian behavior. The current guiding behavior is a starting point for such studies. Alpaca's modular design supports adding side-by-side positioning, pace matching, or speed adaptation, which prior work links to effective and comfortable guidance~\cite{morales2014walking,garrell2012cooperative,repiso2020adaptive,neggers2022speed}.

\begin{table}[t]
\centering
\setlength{\tabcolsep}{3pt}
\caption{Interaction performance in Experiment 2 (successes / attempts). Repetition means restating an utterance the system missed. Latency spans speech-recognition completion to speech-output onset (mean $\pm$ SD).}

\label{tab:demo_interaction}
\begin{tabular*}{\columnwidth}{@{}l!{\extracolsep{\fill}}c!{\extracolsep{0pt}}cc@{}}
\toprule
Outcome & Hallway 1 & Hallway 2 & Atrium \\
\midrule
Destination resolved & 10/10 & 10/10 & 10/10 \\
Question answered & 2/2 & 2/3 & 2/3 \\
Intervention executed & 2/2 & 1/2 & 2/2 \\
Arrived within 0.6\,m & 10/10 & 9/10 & 10/10 \\
Trials without repetition & 8/10 & 7/10 & 10/10 \\
Response latency (s) & $2.8\pm1.1$ & $3.0\pm1.1$ & $2.3\pm0.7$ \\
\bottomrule
\end{tabular*}

\end{table}

\section{Discussion}

\textbf{Implications}. The atrium experiment shows how Alpaca enables the evaluation of SRN algorithms in the field, helping close the gap between development and deployment~\cite{marpally2026socrates}. While our experiments focused on prediction models and MPC, Alpaca's software system and sensor suite make it suitable for deployment and comparison of other methods such as imitation or reinforcement learning policies~\cite{gail_depth,karnan2022scand,raj2024rethinkingsocialrobotnavigation, chen2017cadrl,chen2019crowd,Xie_2023}, learned social cost functions~\cite{kretzschmar_ijrr16,kathuria2025learningimplicitsocialnavigation} or vision-language models~\cite{song2024vlmsocialnavsociallyawarerobot,payandeh2024socialllavaenhancingrobotnavigation}. Alpaca also supports work on SRN infrastructure such as human tracking, localization in crowds, and visual or audio communication. Alpaca's integration of hardware design, perception, control, and interaction enables research at the intersection of problems that are traditionally studied separately, yet introduce both failure points and opportunities when composed together. Finally, while the SRN community has largely focused on navigation-centric algorithms~\citep{mavrogiannis2023challenges}, we believe that Alpaca will empower the community to investigate more interactive downstream applications. Similar deployments could study wayfinding in buildings such as museums, malls, and airports~\cite{BURGARD19993,770401,kanda2010,triebel2016spencer}, assistive guidance for people who are blind~\cite{guerreiro2019cabot}, indoor delivery, and collaboration in shared workplaces. Alpaca's open and modular design makes it an ideal starting point for adding features supporting such future applications, such as a container or a handle~\cite{guerreiro2019cabot}.

\textbf{Limitations}. We tested Alpaca in scripted, short-term interactions in an academic building, emphasizing platform capabilities. Future work will leverage Alpaca as a platform to study long-term, natural HRI in environments with diverse layouts, traffic patterns, and crowd densities. This will require overcoming several technical obstacles. For example, close-proximity interaction is hindered by a perception challenge: pedestrians who enter the LiDAR minimum range or become partially occluded near the platform can be difficult to track, and speech input during navigation is affected by motor noise, ambient building noise, and microphone placement. We did not isolate how such tracking errors affect clearance. Future versions could address these issues through near-field sensing and multi-microphone audio. Because speech recognition is separate from navigation, newer models can be integrated and evaluated without changing the navigation stack. The interaction layer relied on proprietary OpenAI services, which kept onboard compute free for perception and navigation, but mean response onsets of 2.3--3.0\,s (\tabref{tab:demo_interaction}) limited the naturalness of conversation. Open models such as Whisper~\cite{radford2023whisper}, Qwen3-4B~\cite{yang2025qwen3}, and Piper~\cite{piper2025} could replace these services and be evaluated for latency and onboard load. Facial expressions and gaze cues draw on prior HRI findings~\citep{10.5898/JHRI.6.1.Admoni,kalegina2018faces}, but their effect during navigation, such as whether anticipatory gaze influences pedestrian yielding, remains to be evaluated. Future studies should also measure user trust, comfort, and perceived social appropriateness. Finally, the camera and display are fixed to the torso. An actuated pan/tilt mount would let Alpaca face a person while moving in another direction.

\balance
\bibliographystyle{ACM-Reference-Format}
\bibliography{references}

\end{document}